%% file: CameraReady2027.tex
\documentclass[letterpaper]{article} 
\usepackage{aaai2027}  
\usepackage[hyphens]{url}  
\usepackage{graphicx} 
\usepackage{natbib}  
\usepackage{caption} 
\usepackage{algorithm}
\usepackage{algorithmic}

\usepackage{pifont}

\usepackage{booktabs}
\usepackage{multirow}
\usepackage{graphicx}
\usepackage{amssymb}
\usepackage{amsmath}
\usepackage{arydshln}

\usepackage{newfloat}
\usepackage{listings}
\DeclareCaptionStyle{ruled}{labelfont=normalfont,labelsep=colon,strut=off} 
\floatstyle{ruled}
\newfloat{listing}{tb}{lst}{}
\floatname{listing}{Listing}

\usepackage{booktabs}

\title{Free the Normal: Semantic Decoupled Multiple Instance Learning for Weakly Supervised Fine-Grained Video Anomaly Detection}
\author{
    Zhanjie Wu\textsuperscript{\rm 1},
    Mingpi Tan\textsuperscript{\rm 2},
    Haowei Liu\textsuperscript{\rm 3},
    Mengjingcheng Mo\textsuperscript{\rm 2},
    Changjiang Kuang\textsuperscript{\rm 4},\\
    Shuang Li\textsuperscript{\rm 2},
    Jiaxu Leng\textsuperscript{\rm 2},
    Xinbo Gao\textsuperscript{\rm 1}\corresponding
}
\affiliations{
    \textsuperscript{\rm 1} School of Electronic Engineering, Xidian University\\
    \textsuperscript{\rm 2} School of Computer Science and Technology, Chongqing University of Posts and Telecommunications \\
    \textsuperscript{\rm 3} Shenzhen Campus of Sun Yat-Sen University\\
    \textsuperscript{\rm 4} School of Artificial intelligence, Xidian University\\
wuzhanjie66@163.com, lengjx@cqupt.edu.cn, xbgao@mail.xidian.edu.cn
}

\begin{document}

\maketitle

\begin{abstract}

Weakly supervised fine-grained video anomaly detection (WS-FVAD) aims to temporally localize anomalous events and identify their specific categories using only video-level supervision. Existing methods based on traditional Multiple Instance Learning (MIL) typically focus on identifying the most salient anomalous segments while overlooking normal snippets within anomalous videos, thereby introducing inconsistent supervision for normal semantics across videos. To address this issue, we propose Semantic Decoupled MIL (SD-MIL), a model-agnostic and plug-and-play training strategy that decomposes conventional MIL optimization for WS-FVAD into two semantic objectives. First, Anomaly Semantic Preservation (ASP) mines snippets whose target anomaly responses dominate normal responses, and strengthens their alignment with the corresponding anomaly category for discriminative anomaly concept modeling. Second, Normal Semantic Enhancement (NSE) identifies reliable normal snippets according to the opposite response gap, and explicitly enhances their normal category responses with soft normal supervision. By imposing distinct constraints on anomalous and normal semantics, SD-MIL prevents video-level anomaly labels from indiscriminately suppressing normal responses while maintaining strong category discrimination for true anomalous events. Extensive experiments on standard benchmarks demonstrate the effectiveness and generalizability of the proposed training strategy.

\end{abstract}

\begin{links}
    \link{Code}{https://github.com/wuzhanjie123/SD-MIL}
\end{links}

\section{Introduction}
\label{introduction}
Video anomaly detection (VAD) aims to localize events that deviate from normal
patterns in untrimmed videos~\cite{cao2024scene,leng2022anomaly,cao2023new}. To avoid the costly temporal annotations required by fully supervised methods
~\cite{acsintoae2022ubnormal}, weakly supervised VAD (WS-VAD) learns from
video-level labels~\cite{zhang2023exploiting,chen2023tevad,ovvad,wang2025federated}.
Nevertheless, binary anomaly detection provides limited information for practical decision-making, as different anomalous events may require substantially different responses. Weakly supervised fine-grained VAD (WS-FVAD) \cite{vadclip,zhang2026finevad} therefore extends WS-VAD by requiring models to jointly localize anomalous events and identify their specific categories using only video-level supervision.
\begin{figure}[t]
    \centering
    \includegraphics[width=1\linewidth]{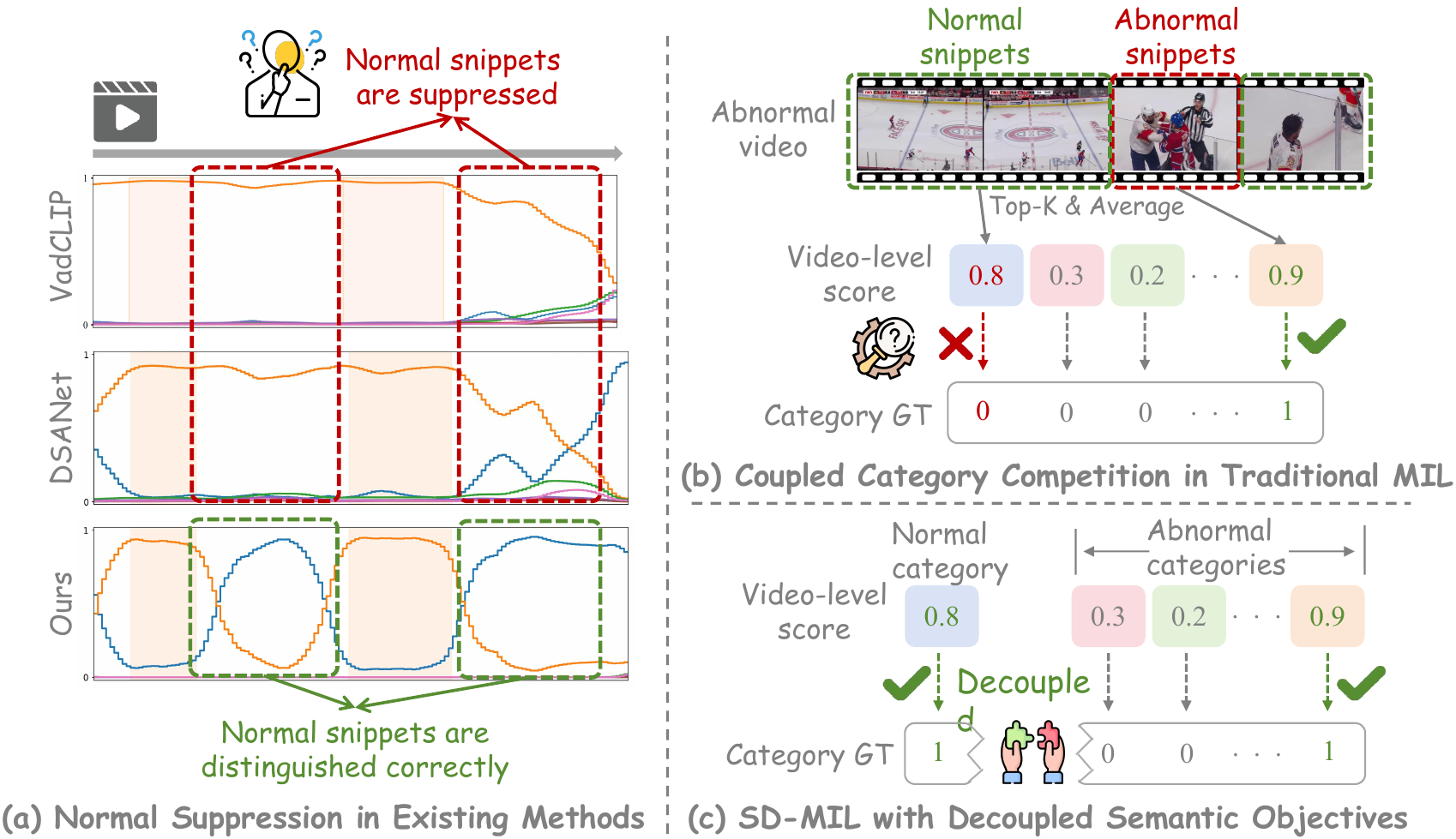}
    \caption{Motivation of SD-MIL. (a) Conventional MIL suppresses normal responses and over-activates anomalies. (b) The coupled category competition causes inconsistent normal-semantic optimization across videos. (c) SD-MIL decouples the objectives to preserve cross-video normal consistency while maintaining anomaly discrimination.
    }
    \label{fig:intro}
\end{figure}

Recent WS-FVAD methods commonly exploit pretrained vision-language models to associate snippet-level video representations with textual category semantics. From the modeling perspective, these methods can generally be grouped into two paradigms. Single-branch methods directly construct an alignment map through visual-textual similarity \cite{vadclip,yin2026dsanet}, whereas dual-branch methods combine cross-modal alignment scores with predictions from an additional visual classification branch \cite{wang2025lec}. Despite their architectural differences, both paradigms are typically optimized using Multiple Instance Learning (MIL) \cite{maron1997framework}. Specifically, each video is treated as a bag of temporal snippets, and the snippets with the highest responses to each category are aggregated to produce video-level predictions.

However, as illustrated by the response curves in Fig.~\ref{fig:intro}(a), existing methods often suppress normal responses within anomalous videos. We argue that this phenomenon to a fundamental limitation of full-category MIL. Conventional MIL focuses on mining the most salient snippets that support the video-level category, while overlooking the coexistence of normal and anomalous content in untrimmed anomalous videos. Although only a portion of the snippets may correspond to the labeled anomaly, the entire video is assigned the corresponding anomaly category label, and the normal class and multiple anomaly classes are jointly optimized through a single bag-level objective. Consequently, the normal category serves as a positive target in normal videos but becomes a competing negative category in anomalous videos, causing semantically similar normal snippets to receive conflicting optimization signals across video bags, as shown in Fig.~\ref{fig:intro}(b). As a result, the suppressed normal snippets may not only be misidentified as anomalous but also be absorbed by specific anomaly categories, thereby degrading both temporal localization and fine-grained category discrimination.  

To address this issue, we propose Semantic Decoupled Multiple Instance Learning (SD-MIL), a model-agnostic and plug-and-play training strategy that decomposes conventional MIL optimization into two complementary semantic objectives, shown in Fig.~\ref{fig:intro}(c). Specifically, the first objective, Anomaly Semantic Preservation (ASP), focuses on discriminative anomaly concept modeling. Instead of selecting snippets solely according to their absolute anomaly responses, ASP measures the relative dominance of the target anomaly response over the normal response. It then mines abnormal snippets and performs video-level classification only within the space of anomaly category. In this manner, the normal response serves as a snippet-level reference for assessing anomaly reliability rather than as a video-level negative category, thereby preserving category discrimination without indiscriminately suppressing normal semantics. 
The second objective, Normal Semantic Enhancement (NSE), explicitly identifies and strengthens reliable normal evidence. Symmetric to ASP, NSE measures the relative dominance of the normal response over the corresponding anomaly response and selects snippets that are more likely to represent normal content. Note that since these snippets are mined under video-level supervision and may contain noise, NSE does not impose hard pseudo-labels. Instead, it applies soft normal supervision to conservatively enhance their responses of normal calss. In a word, ASP and NSE therefore assign different semantic constraints to abnormal and normal snippets, allowing the model to learn discriminative anomaly categories while maintaining consistent normal semantics across both normal and anomalous videos.
Moreover, SD-MIL does not rely on a specific network architecture or introduce additional inference modules. It directly operates on the alignment map produced by existing WS-FVAD models and can therefore be integrated into both single-branch and dual-branch paradigms.

Our main contributions are summarized as follows:
1) We identify a previously overlooked normal semantic optimization conflict in WS-FVAD, showing that conventional full-category MIL imposes inconsistent supervision on semantically normal snippets across normal and anomalous videos.
2) We propose SD-MIL, a model-agnostic training strategy that decouples conventional MIL optimization into ASP and NSE, ensuring consistent optimization of normal semantics cross videos while preserving discriminative anomaly learning.
3) Extensive experiments across standard benchmarks and representative WS-FVAD methods demonstrate the effectiveness and plug-and-play capability of the proposed training strategy.

\section{Related Work}

\subsection{Weakly Supervised Video Anomaly Detection}

WS-VAD aims to temporally localize anomalous events using only video-level
annotations. Existing methods can be categorized into one-stage
and two-stage paradigms. One-stage methods directly predict snippet-level
anomaly scores from video-level supervision, by formulating each
video as a bag of snippets under the MIL framework. Sultani et al.~\cite{realad}
first introduced this formulation, which enables snippet-level localization
without temporal annotations. Subsequent studies improve one-stage WS-VAD
through temporal context modeling~\cite{wu2021learning,lv2021localizing,purwanto2021dance},
discriminative representation learning~\cite{RTFM,mgfn,leng2024beyond}, robust anomaly
modeling~\cite{lv2023unbiased,zhou2023dual}, and vision-language priors
~\cite{pu2024learning,yang2024text,chen2024prompt,leng2025piercingeye}.
In contrast, two-stage methods first generate coarse proposals or pseudo-labels and then refine anomaly classification and temporal localization through label optimization or candidate selection~\cite{zhong2019graph,zaheer2020claws,li2022self,feng2021mist}. 
Despite these advances, existing WS-VAD methods mainly focus on binary anomaly
detection, without distinguishing their specific categories.

\subsection{Fine-grained Video Anomaly Detection}
Beyond WS-VAD, WS-FVAD also identifies anomaly categories.
Recent WS-FVAD methods improve category-aware anomaly understanding through
vision-language semantics and representation refinement. VadCLIP~\cite{vadclip}
introduces CLIP-based cross-modal alignment, while ReFLIP-VAD
~\cite{dev2024reflip}, ITC~\cite{liu2024injecting}, and Ex-VAD
~\cite{huang2025exvad} enhance it through prompt reparameterization, category
text clues, and VLM/LLM-generated explanations, respectively. Beyond semantic
enrichment, DSANet~\cite{yin2026dsanet} disentangles event and background
representations, LEC-VAD~\cite{wang2025lec} models local consistency, and
Fine-VAD~\cite{zhang2026finevad} progressively aligns supervision across
different granularities.
Existing WS-FVAD methods generally follow the conventional MIL paradigm, mining high-response snippets to learn anomaly categories. However, this optimization often overlooks normal snippets within anomalous videos, leading to suppressed normal responses and inconsistent normal semantics across different video types. 
Although DSANet~\cite{yin2026dsanet} introduces learned normal prototypes
for normality modeling, it still relies on the conventional MIL objective
without explicitly decoupling anomaly and normal semantic learning. 
Our SD-MIL addresses this limitation by decoupling these objectives.

\section{Method}
\label{sec:method}

\subsection{Overview}
\label{sec:problem_formulation}

\textbf{Problem formulation.}
WS-FVAD aims to detect anomalous events and identify their specific
categories using only video-level supervision. Given an untrimmed video
$V_i$, we denote its video-level category label by
$c_i\in\{0,1,\ldots,C-1\}$, where $C$ is the total number of categories and
$c_i=0$ represents a normal video. A video with $c_i\neq 0$ is considered
anomalous and is associated with anomaly category $c_i$.

\begin{figure*}[t]
    \centering
    \includegraphics[width=0.9\linewidth]{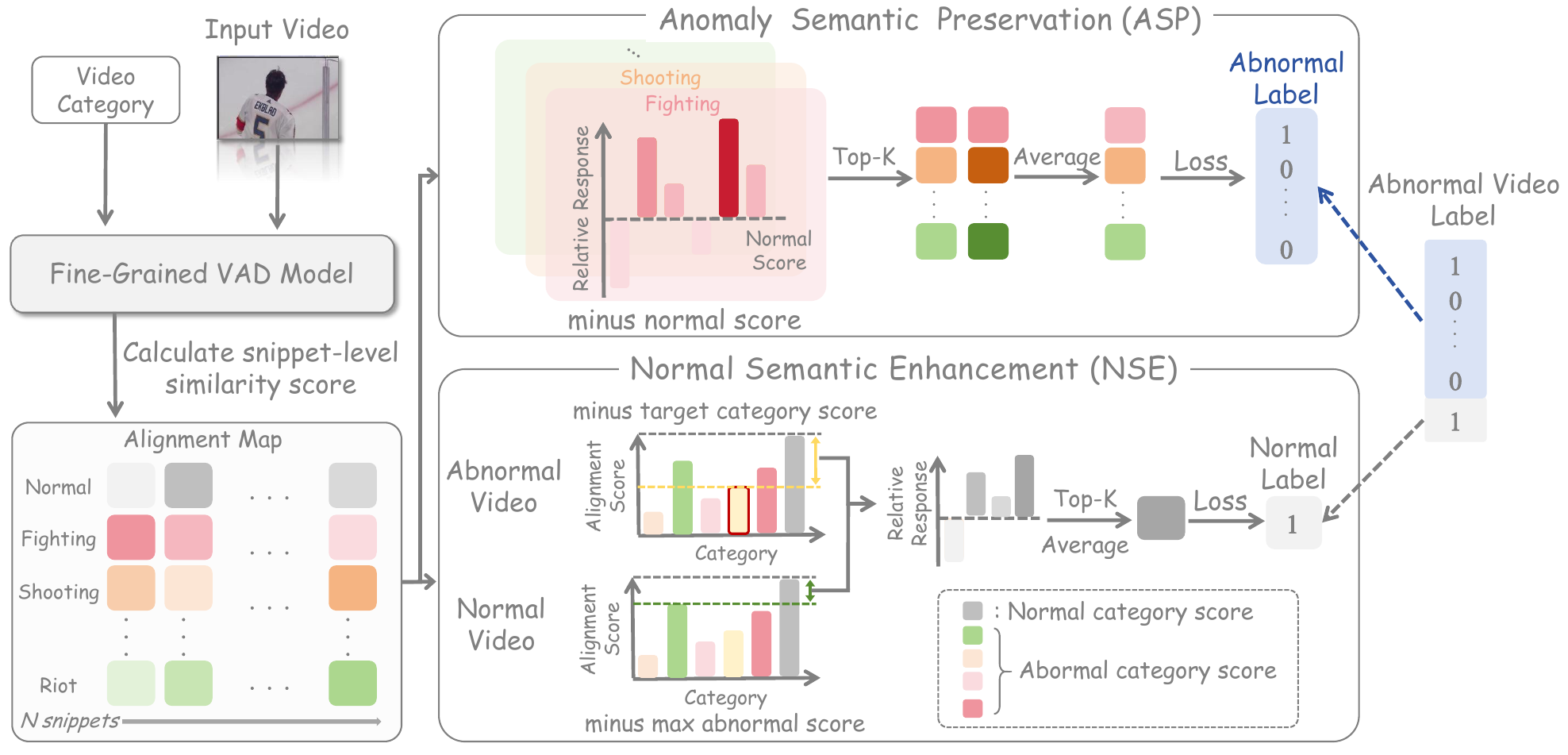}
    \caption{Overview of SD-MIL. The alignment map from a fine-grained VAD model is optimized through two decoupled objectives: ASP mines abnormal snippets using
relative responses and performs video-level classification only within the abnormal category space. NSE mines reliable normal snippets from both normal and anomalous videos using symmetric relative responses, and enhances their normal semantics with one-class normal supervision.}
    \label{fig:framework}
\end{figure*}

\textbf{Overall framework.}
As illustrated in Fig.~\ref{fig:framework}, our framework consists of a
generic fine-grained VAD model and the proposed SD-MIL objective. Given an 
untrimmed video $V=\{x_t\}_{t=1}^{L}$. The model produces a snippet-level
alignment map $\mathbf{Z}\in\mathbb{R}^{L\times C}$, where each entry denotes
the response of a snippet to a normal or anomaly category.
Existing WS-FVAD models usually obtain $\mathbf{Z}$ through either a
single-branch paradigm~\cite{vadclip} or a dual-branch
paradigm~\cite{wang2025lec}. The former directly constructs the alignment map
through visual-textual similarity:
\begin{equation}
\mathbf{Z}
=
\mathbf{Z}^{vt}
=
\left[
z_{t,c}^{vt}
\right]_{t=1,c=0}^{L,C-1},
\qquad
z_{t,c}^{vt}
=
\mathrm{sim}
\left(
\mathbf{h}_{t},
\mathbf{q}_{c}
\right),
\label{eq:single_branch}
\end{equation}
where $z_{t,c}^{vt}$ is the $(t,c)$-th entry of the visual-textual alignment
map $\mathbf{Z}^{vt}$, $\mathbf{h}_{t}$ denotes the visual representation of
snippet $x_t$, and $\mathbf{q}_{c}$ denotes the text embedding of category
$c$.

The latter further combines the visual-textual alignment map
$\mathbf{Z}^{vt}$ with a visual prediction map
$\mathbf{Z}^{v}=[z_{t,c}^{v}]_{t=1,c=0}^{L,C-1}$:
\begin{equation}
\mathbf{Z}
=
\mathbf{Z}^{vt}
+
\mathbf{Z}^{v},
\qquad
z_{t,c}
=
z_{t,c}^{vt}
+
z_{t,c}^{v}.
\label{eq:dual_branch}
\end{equation}

The proposed SD-MIL operates only on the resulting snippet-level alignment
map $\mathbf{Z}$ and is therefore agnostic to its construction paradigm. In
addition to our baseline model, we integrate SD-MIL into
VadCLIP~\cite{vadclip} and DSANet~\cite{yin2026dsanet} without changing their
network architectures or inference procedures. The corresponding
plug-and-play results are reported in Table~\ref{tab:main_results_and_plugin}.

\subsection{Why is Conventional MIL Suboptimal?}
\label{sec:rethinking_mil}

\textbf{Conventional MIL learning.}
Given the snippet-level alignment map $\mathbf{Z}$ produced by a fine-grained
VAD model, conventional MIL is commonly adopted because snippet-level
annotations are unavailable. 
For each category $c$, MIL selects the top-$K$ snippets with the highest
responses, whose index set is denoted by
$\mathcal{I}^{(c)}_{\mathrm{top}\text{-}K}$, and aggregates them into a
video-level logit:
\begin{equation}
\bar{z}_{c}
=
\frac{1}{K}
\sum_{t\in\mathcal{I}^{(c)}_{\mathrm{top}\text{-}K}}
z_{t,c},
\qquad
c=0,\ldots,C-1.
\label{eq:mil_pooling}
\end{equation}

The video-level probability of category $c$ is computed by
\begin{equation}
\bar{p}_{c}
=
\frac{\exp(\bar{z}_{c}/\tau)}
{\sum_{j=0}^{C-1}\exp(\bar{z}_{j}/\tau)},
\qquad
c=0,\ldots,C-1,
\label{eq:mil_probability}
\end{equation}

Let $\mathbf{y}\in\{0,1\}^{C}$ be the one-hot
video-level label. Conventional MIL is optimized by
\begin{equation}
\mathcal{L}_{\mathrm{MIL}}
=
-
\sum_{c=0}^{C-1}
y_c\log\bar{p}_c.
\label{eq:base_mil_loss}
\end{equation}

\textbf{Normal semantic optimization conflict.}
Under the conventional full-category MIL objective, the video-level normal probability $\bar{p}_{0}$ is optimized toward opposite targets in normal and anomalous videos:
\begin{equation}
    \bar{p}_{0}
    \rightarrow
    \begin{cases}
        1, & V \in \mathcal{V}^{n}, \\
        0, & V \in \mathcal{V}^{a},
    \end{cases}
    \label{eq:video_level_normal_conflict}
\end{equation}
where $\mathcal{V}^{n}$ and $\mathcal{V}^{a}$ denote the normal and anomalous
video sets, respectively. This opposite optimization direction induces a normal semantic optimization conflict across video bags. In anomalous videos, the normal category is optimized as a competing negative against the target anomaly category, even though many snippets may still be normal. As a result, the normal semantics of these snippets may be indirectly suppressed and gradually absorbed by anomaly responses.

Therefore, the key limitation of conventional MIL is that it uses a single
bag-level objective to jointly handle anomaly category learning and normal
semantic learning, although these two semantics require different constraints
inside anomalous videos.

\subsection{Semantic Decoupled MIL}
\label{sec:dmil}
Based on this observation, we argue that fine-grained MIL should decouple anomaly category learning from normal semantic learning. Specifically, the anomaly learning objective should preserve discriminative anomaly semantics within the anomaly category space, without forcing the normal class to participate as a competing negative category in anomalous videos. Correspondingly, the normal learning objective should explicitly identify reliable normal snippets and enhance their normal semantic representations. To this end, we propose SD-MIL, which decomposes conventional MIL optimization into two semantic objectives: Anomaly Semantic Preservation (ASP) and Normal Semantic Enhancement (NSE). Specifically, ASP optimizes video-level anomaly classification only among anomaly categories to maintain anomaly category discrimination, while NSE mines reliable normal snippets and enhances their normal semantics through soft normal supervision.

\textbf{Anomaly Semantic Preservation.}
For anomalous videos, conventional full-category MIL optimizes video-level
predictions over both the normal category and anomaly categories, which may
force the normal category to act as a competing negative class. To avoid this
coupled competition, ASP performs video-level classification only within the
anomaly category space. Meanwhile, instead of relying on the absolute anomaly
response, ASP measures anomaly evidence by its relative dominance over the
normal response.

For each anomaly category $c$, we compute the abnormal response as
\begin{equation}
    r^{A}_{t,c}
    =
    z_{t,c}
    -
    z_{t,0},
    \quad c=1,\dots,C-1,
    \label{eq:asp_relative_score}
\end{equation}
where $z_{t,0}$ denotes the normal response. Here the normal response serves
as a snippet-level reference for measuring anomaly dominance, rather than as a video-level negative class. We do not apply stop-gradient to the normal response; its gradients are
preserved through the relative response.
A larger $r^{A}_{t,c}$ indicates that snippet $t$ supports anomaly category $c$ more strongly than normal semantics, which helps avoid selecting ambiguous normal snippets with high absolute anomaly
responses. 

ASP then selects the top-$K_A$ snippets according to $r^{A}_{t,c}$ and
aggregates the selected relative responses into a video-level anomaly logit:
\begin{equation}
    \bar{r}^{A}_{c}
    =
    \frac{1}{K_A}
    \sum_{t\in\mathcal{I}^{A}_{c}}
    r^{A}_{t,c},
    \label{eq:asp_pooling}
\end{equation}
where $\mathcal{I}^{A}_{c}$ denotes the indices of the top-$K_A$ snippets with
the largest $r^{A}_{t,c}$, and
$K_A=\max(\lfloor L/\rho_A \rfloor+1,1)$. Here $\rho_A$ is the top-$K$ base
for ASP. The video-level anomaly probability is computed only over anomaly categories:
\begin{equation}
    \bar{p}^{A}_{c}
    =
    \frac{
        \exp(\bar{r}^{A}_{c}/\tau)
    }{
        \sum_{j=1}^{C-1}
        \exp(\bar{r}^{A}_{j}/\tau)
    },
    \quad c=1,\dots,C-1.
    \label{eq:asp_softmax}
\end{equation}
The ASP loss is defined as
\begin{equation}
    \mathcal{L}_{\mathrm{ASP}}
    =
    -
    \sum_{c=1}^{C-1}
    y^{a}_{c}
    \log
    \bar{p}^{A}_{c},
    \label{eq:asp_loss}
\end{equation}
where $\mathbf{y}^{a}$ denotes the video-level anomaly label over anomaly
categories. In this way, ASP preserves anomaly category discrimination by
mining abnormal snippets first via relative response and then perform anomaly category classification objective.
\begin{table*}[t]
\centering
\setlength{\tabcolsep}{1.2mm}
\begin{tabular}{l|cccccc|cccccc}
\toprule
\multirow{2}{*}{\textbf{Method}}
& \multicolumn{6}{c|}{\textbf{XD-Violence (mAP @IoU\%)}}
& \multicolumn{6}{c}{\textbf{UCF-Crime (mAP @IoU\%)}} \\
\cmidrule(lr){2-7}
\cmidrule(lr){8-13}
& 0.1 & 0.2 & 0.3 & 0.4 & 0.5 & AVG
& 0.1 & 0.2 & 0.3 & 0.4 & 0.5 & AVG \\
\midrule

AVVD {\scriptsize TMM'23}
& 30.51 & 25.75 & 20.18 & 14.83 & 9.79 & 20.21
& 10.27 & 7.01 & 6.25 & 3.42 & 3.29 & 6.05 \\

ITC {\scriptsize TIP'24}
& 40.83 & 32.80 & 25.42 & 19.65 & 15.47 & 26.83
& 13.54 & 9.24 & 7.45 & 5.46 & 3.79 & 7.90 \\

ReFLIP {\scriptsize TCSVT'24}
& 39.24 & 33.45 & 27.71 & 20.86 & 17.22 & 27.36
& 14.23 & 10.34 & 9.32 & 7.54 & 6.81 & 9.62 \\

ExVAD {\scriptsize ICML'25}
& 40.14 & 32.75 & 28.78 & 20.15 & 18.35 & 28.23
& 16.51 & 12.35 & 9.41 & 7.82 & 4.65 & 10.15 \\

LEC-VAD {\scriptsize ICML'25}
& \textbf{48.78} & \underline{40.94} & 34.28 & 28.02 & 23.68 & 35.14
& 19.65 & 17.17 & 14.37 & 9.45 & 7.18 & 13.56 \\

Fine-VAD {\scriptsize CVPR'26}
& 44.06 & 36.69 & 31.22 & 25.80 & 21.58 & 31.87
& 21.43 & \underline{18.62} & \textbf{16.25} & \textbf{11.41} & 7.26 & \underline{14.99} \\

\midrule

VadCLIP {\scriptsize AAAI'24}
& 37.03 & 30.84 & 23.38 & 17.90 & 14.31 & 24.70
& 11.72 & 7.83 & 6.40 & 4.53 & 2.93 & 6.68 \\

VadCLIP + \textbf{SD-MIL}
& 38.18 & 31.66 & 26.28 & 20.63 & 13.57 & 26.07 {\tiny $(+1.37)$}
& 11.80 & 9.59 & 6.73 & 6.13 & 5.04 & 7.85 {\tiny $(+1.17)$} \\

\hdashline[1pt/1.5pt]
DSANet {\scriptsize AAAI'26}
& 40.93 & 34.63 & 28.21 & 22.70 & 17.89 & 28.87
& 21.39 & 14.96 & 11.74 & 8.98 & \underline{8.00} & 13.01 \\

DSANet + \textbf{SD-MIL}
& 45.34 & 39.71 & 34.36 & 28.87 & 23.80 & 34.42 {\tiny $(+5.55)$}
& \underline{21.65} & 17.51 & 13.62 & 9.63 & \textbf{8.10} & 14.10 {\tiny $(+1.09)$} \\

\hdashline[1pt/1.5pt]
Baseline
& 46.97 & 39.72 & \underline{34.85} & \underline{30.08} & \underline{26.20} & \underline{35.56}
& 20.86 & 17.60 & 13.95 & 11.18 & 6.12 & 13.94 \\
\textbf{Baseline + SD-MIL}
& \underline{48.48} & \textbf{41.38} & \textbf{36.46} & \textbf{31.54} & \textbf{27.33} & \textbf{37.04} {\tiny $(+1.48)$}
& \textbf{26.68} & \textbf{21.85} & \underline{14.47} & \underline{11.28} & 6.26 & \textbf{16.11} {\tiny $(+2.17)$} \\

\bottomrule
\end{tabular}
\caption{Comparison with state-of-the-art methods and plug-and-play
evaluation of SD-MIL on XD-Violence and UCF-Crime. The best results
are highlighted in bold, and the second-best results are underlined.}
\label{tab:main_results_and_plugin}
\end{table*}

\textbf{Normal Semantic Enhancement.}
While ASP preserves anomaly semantics within the anomaly category space, NSE
aims to explicitly enhance normal semantics by mining reliable normal
snippets. Similar to ASP, NSE mines normal snippets using the
opposite relative response.

For each video, the normal response is defined as the normal
category probability $p_{t,0}$, where
$\mathbf{p}_t=\operatorname{softmax}(\mathbf{z}_t)$.
For an anomalous video with anomaly label $y_a$, the target anomaly
response is defined as $p_{t,y_a}$. For a normal video, where no
target anomaly category is available, we use the maximum probability
over all anomaly categories as the potential anomaly response:
\begin{equation}
    p^{A}_{t}
    =
    \begin{cases}
        p_{t,y_a}, & V \in \mathcal{V}^{a}, \\
        \max_{1\le c\le C-1} p_{t,c}, & V \in \mathcal{V}^{n}.
    \end{cases}
    \label{eq:nse_target_anomaly_logit}
\end{equation}
The normal response is then computed as
\begin{equation}
    r^{N}_{t}
    =
    p_{t,0}
    -
    p^{A}_{t}.
    \label{eq:nse_reliability_score}
\end{equation}
A larger $r^{N}_{t}$ indicates that snippet $t$ is more dominated
by normal semantics than by anomaly semantics.
NSE selects the top-$K_N$ snippets with the largest $r^{N}_{t}$,
whose indices are denoted by $\mathcal{I}^{N}$.
Here, $K_N=\max(\lfloor L/\rho_N \rfloor+1,1)$, and $\rho_N$
is the top-$K$ base for NSE.

Since these snippets are mined from video-level supervision rather than ground-truth snippet annotations, we do not treat them as hard normal labels.
Instead, we use a soft normal target $\gamma<1$ to conservatively enhance
their normal semantics. The NSE loss is defined over the normal responses of the selected snippets as 
\begin{equation}
    \mathcal{L}_{\mathrm{NSE}}
    =
    -
    \frac{1}{K_N}
    \sum_{t\in\mathcal{I}^{N}}
    \left[
        \gamma \log p_{t,0}
        +
        (1-\gamma)\log(1-p_{t,0})
    \right].
    \label{eq:nse_loss}
\end{equation}
The soft target serves as a confidence anchor rather than a hard pseudo label,
encouraging reliable normal snippets to maintain high normal responses while
reducing over-confident supervision on noisy mined snippets.

\textbf{Overall objective.}
The final SD-MIL objective is formulated as
\begin{equation}
    \mathcal{L}_{\mathrm{SD\text{-}MIL}}
    =
    \mathcal{L}_{\mathrm{ASP}}
    +
    \lambda
    \mathcal{L}_{\mathrm{NSE}},
    \label{eq:sdmil_loss}
\end{equation}
where $\lambda$ balances anomaly semantic preservation and normal semantic
enhancement.

\section{Experiments}
\label{experiments}

\subsection{Datasets and Evaluation Metrics}

We conduct experiments on two widely-used benchmarks: XD-Violence \cite{Wu2020HLnet} and UCF-Crime \cite{realad}. For fine-grained evaluation, we follow previous work \cite{zhang2026finevad}, computing mean Average Precision (mAP) under IoU thresholds of 0.1 to 0.5 with step 0.1, and report the average mAP (AVG) over all thresholds. 

\subsection{Implementation Details}
\textbf{Baseline architecture and training.} Our baseline adopts the dual-branch design of LEC-VAD~\cite{wang2025lec}.
The visual-textual branch combines frozen CLIP (ViT-B/16) visual features
with category text embeddings adapted by the lightweight text adapter from
DSANet~\cite{yin2026dsanet} to compute alignment scores.
These scores are fused with the category scores from the visual prediction
branch to obtain the final responses.
The model is trained for 10 epochs using AdamW on a single NVIDIA RTX A6000 GPU. The batch sizes are 64 and 96, and the learning rates are $1\times10^{-4}$ and $1\times10^{-5}$ for UCF-Crime and XD-Violence, respectively.

\textbf{Inference.}
Following LEC-VAD~\cite{wang2025lec}, we use a two-step
thresholding strategy to generate anomaly instances.
We first retain categories with video-level activations above
$\theta_v=0.2$, then select snippets with $p_{t,c}>\theta_s=0.3$
and merge consecutive candidates.
Following AutoLoc~\cite{shou2018autoloc}, we use the outer-inner
score as the confidence of each instance.

\textbf{SD-MIL hyperparameters.}
We set $\lambda=0.1$ for both datasets and set $\gamma$ to 0.8 on UCF-Crime and 0.9 on XD-Violence. The top-$K$
bases $(\rho_A,\rho_N)$ are set to $(16,16)$ for UCF-Crime and $(8,32)$ for
XD-Violence, respectively.

\subsection{Comparison with State-of-the-Art Methods}
\paragraph{Main Results.}
We compare our model with representative WS-FVAD methods
\cite{avvd,vadclip,liu2024injecting,dev2024reflip,huang2025exvad,
wang2025lec,yin2026dsanet,zhang2026finevad} on XD-Violence and UCF-Crime.
As shown in Table~\ref{tab:main_results_and_plugin}, SD-MIL improves the AVG mAP from 35.56\% to 37.04\% on XD-Violence and from 13.94\% to 16.11\% on UCF-Crime, achieving the best overall performance on both benchmarks. These results demonstrate that SD-MIL consistently improves category discrimination and temporal localization across different IoU criteria. On XD-Violence, SD-MIL maintains clear gains even under stricter IoU thresholds, suggesting that alleviating normal suppression reduces anomaly activations in surrounding normal regions and produces more accurate temporal boundaries. 
In contrast, the improvements on UCF-Crime are more pronounced at relatively low IoU thresholds. This difference can be attributed to the more complex temporal characteristics of UCF-Crime, where anomalous events often exhibit gradual onset, intermittent occurrence, and ambiguous boundaries. Under such conditions, ASP and NSE can reliably identify discriminative anomaly-centric snippets but may not fully recover the complete temporal extent of an event. Nevertheless, the substantial AVG improvement on UCF-Crime demonstrates robust fine-graineddetection across IoU thresholds.

\paragraph{Plug-and-play evaluation.}
Table~\ref{tab:main_results_and_plugin} also evaluates the plug-and-play capability of
SD-MIL on VadCLIP, DSANet, and our baseline. For each host model, we keep the architecture and inference protocol unchanged, replacing only the original MIL objective. SD-MIL improves the average performance of all models on both datasets, with AVG gains of 1.17/1.09/2.17 on UCF-Crime and 1.37/5.55/1.48 on XD-Violence for VadCLIP/DSANet/Baseline, respectively. 
These results show that the proposed SD-MIL is model-agnostic and can generalize across
different fine-grained VAD architectures.

\subsection{Ablation Studies}
\paragraph{Effectiveness of Objective Decoupling.} To verify that the improvement comes from objective decoupling rather than
simply adding normal supervision, Table~\ref{tab:component_ablation} evaluates the necessity of the
objectives. Adding NSE to conventional MIL only improves the AVG mAP from
35.56\% to 35.58\%, showing that normal supervision alone cannot resolve the
optimization conflict while the normal class remains a competing negative in
anomalous videos. Replacing MIL with ASP using absolute responses improves the AVG mAP to 35.91\%, indicating the benefit of removing normal-category competition. Relative response mining further improves the performance to 36.04\%. Combining ASP with NSE further improves the
performance to 37.04\%, yielding gains of 1.48\% over MIL and 1.00\% over ASP
alone. These results demonstrate that objective decoupling is
essential: ASP removes the inappropriate competition from anomaly
classification, while NSE provides a corresponding constraint for reliable normal evidence after the objectives are separated.

\begin{table}[t]
\centering
\setlength{\tabcolsep}{5pt}
\begin{tabular}{lccc}
\toprule
\textbf{Training Objective} & \textbf{ASP} &
\textbf{NSE} & \textbf{AVG} \\
\midrule
MIL       & --   & --   & 35.56 \\
MIL + NSE & --   & Rel. & 35.58 \\
ASP only  & Abs. & --   & 35.91 \\
ASP only  & Rel. & --   & 36.04 \\
\midrule
SD-MIL    & Abs. & Rel. & 36.19 \\
SD-MIL    & Rel. & Abs. & 36.93 \\
SD-MIL    & Rel. & Rel. & \textbf{37.04} \\
\bottomrule
\end{tabular}
\caption{Ablation study of objective decoupling and response
mining on XD-Violence. Abs. and Rel. denote absolute and
relative response mining, respectively.}
\label{tab:component_ablation}
\end{table}
\paragraph{Effect of Relative Response Mining.} To determine whether response differences improve snippet selection beyond objective decoupling, Table~\ref{tab:component_ablation} compares absolute and relative response mining. Using relative rather than absolute response improves the AVG mAP from 36.19\% to 37.04\% for ASP and from 36.93\% to 37.04\% for NSE, respectively. This consistent improvement demonstrates the effectiveness of
relative response mining: comparing each semantic response with its competing
response enables more reliable selection of both anomaly and normal evidence.

\paragraph{Quality of Snippet Selection.}
We further evaluate the quality of selected snippets in
Table~\ref{tab:selection_hit_ratio} using two otherwise identical models,
one with absolute responses and the other with relative responses.
For ASP, relative response achieves a comparable hit ratio to absolute response
(68.21\% vs. 69.68\%). However, by considering the normal
response as a reference, it favors snippets with stronger anomaly-normal discrimination, leading to better detection performance.
For NSE, relative response substantially improves the hit ratio from 32.19\% to
72.91\%, demonstrating that normal response alone is unreliable for identifying
normal evidence. These results provide direct evidence that relative responses
improve the quality of the evidence supplied to both objectives.

\begin{table}[t]
\centering
\setlength{\tabcolsep}{3mm}
\begin{tabular}{lcc}
\toprule
\textbf{Module} & \textbf{Mining Strategy} & \textbf{Hit Ratio} \\
\midrule
\multirow{2}{*}{ASP}
& Absolute response & \textbf{69.68} {\scriptsize $(6061/8698)$} \\
& Relative response & 68.21 {\scriptsize $(5933/8698)$} \\
\midrule
\multirow{2}{*}{NSE}
& Absolute response & 32.19 {\scriptsize $(758/2355)$} \\
& Relative response & \textbf{72.91} {\scriptsize $(1717/2355)$} \\
\bottomrule
\end{tabular}
\caption{
Selection hit ratio of absolute and relative response mining on
XD-Violence. The hit ratio is computed as the number of correctly selected snippets divided by the total number of selected snippets across all anomalous videos.
}
\label{tab:selection_hit_ratio}
\end{table}

\begin{figure}[t]
    \centering
    \includegraphics[width=1\linewidth]{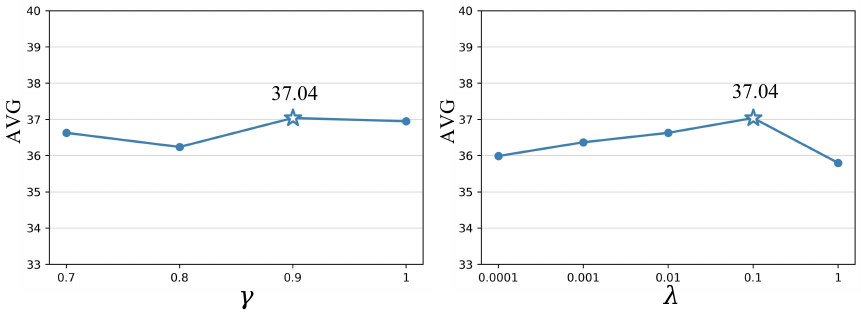}
    \caption{Sensitivity analysis of hyper-parameters.}
    \label{fig:hyperparameter-sensitivity}
\end{figure}

\begin{figure*}[h]
    \centering
    \includegraphics[width=0.9\linewidth]{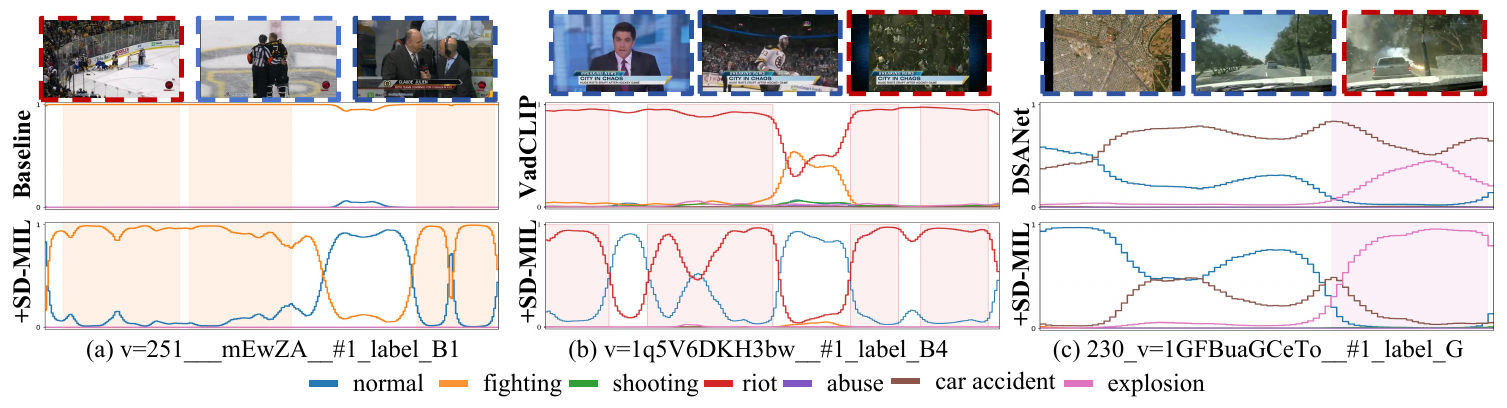}
    
    \caption{Fine-grained prediction curves comparing the baseline with its SD-MIL variant, together with the corresponding results on VadCLIP and DSANet. Shaded regions indicate ground-truth anomalous intervals.}
    \label{fig:fine-grained-curves}
\end{figure*}

\paragraph{Hyperparameter Sensitivity.}
Figure~\ref{fig:hyperparameter-sensitivity} analyzes the effects of $\gamma$ and $\lambda$. Performance peaks at $\gamma=0.9$, while smaller values provide a weak normal constraint and $\gamma=1$ slightly amplifies noise from selected snippets. For $\lambda$, the best result is obtained at 0.1. Smaller values make the NSE constraint ineffective, whereas larger values overemphasize normal
evidence and weaken anomaly category learning. We therefore use
$\gamma=0.9$ and $\lambda=0.1$ by default.

\subsection{Qualitative Results}

\paragraph{Fine Grained Curves.}
To examine the effect of SD-MIL on temporal localization, Fig.~\ref{fig:fine-grained-curves}
compares its prediction curves with conventional MIL. Conventional MIL extends anomaly activation into normal snippets, suppressing
their normal responses, whereas SD-MIL restores normal responses and
concentrates anomaly responses around true anomalous segments. Similar improvements on VadCLIP and DSANet demonstrate that the objective is model-agnostic across different fine grained VAD architectures.

\begin{figure}[t]
    \centering
    \includegraphics[width=0.9\linewidth]{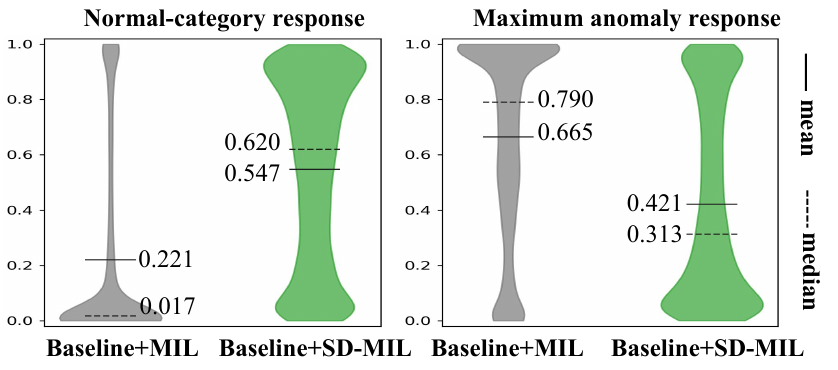}
    \caption{Response distributions on normal snippets inside anomalous videos. }
    \label{fig:normal-response}
    
\end{figure}

\paragraph{Analysis of Normal Suppression.}
To directly examine whether SD-MIL alleviates the normal suppression caused by conventional MIL, we focus on normal context within anomalous videos. Under normal suppression, such snippets are expected to exhibit low normal responses and high maximum anomaly responses. As shown in
Fig.~\ref{fig:normal-response}, Baseline+MIL yields normal response
mean/median values of $0.221/0.017$ and maximum anomaly response values of $0.665/0.790$. Baseline+SD-MIL increases the former to $0.547/0.620$ and reduces the latter to $0.421/0.313$. These results provide direct evidence that the proposed decoupled objective preserves normal semantics, suppresses undesired anomaly activation, and mitigates the semantic coupling of conventional MIL.

\paragraph{Analysis across Normal Response Levels.} To assess whether SD-MIL remains effective at different levels of normal
suppression, we group snippets from the normal portions of anomalous videos into Low, Medium, and High groups by baseline normal response quantiles, using the same groups for both models.
SD-MIL yields the largest gains when the baseline normal response is weak. In the Low and Medium groups, it increases the normal response from $0.001/0.028$ to $0.381/0.569$ and reduces the maximum anomaly response from $0.910/0.802$ to $0.596/0.397$, respectively. The smaller changes in the High group are expected because the baseline already produces strong normal responses and weak anomaly activation. This pattern indicates that SD-MIL is
particularly effective under severe normal suppression.

\begin{figure}[t]
    \centering
    \includegraphics[width=1\linewidth]{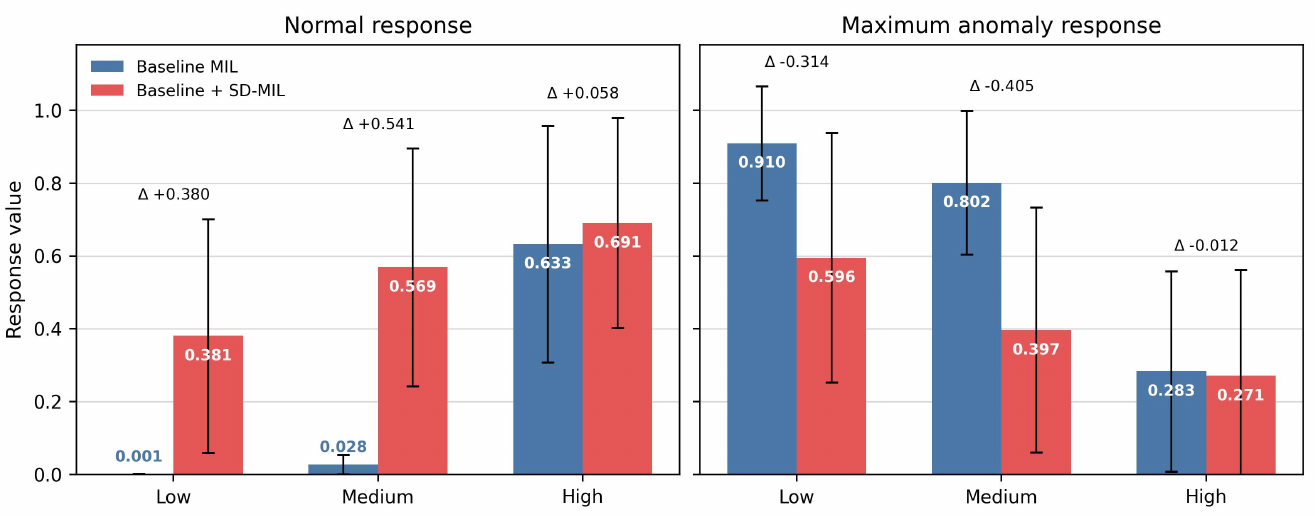}
    \caption{Analysis of normal suppression under different normal responses levels on XD-Violence.}
    \label{fig:Normal-suppression}
    
\end{figure}

\begin{figure}[t]
    \centering
    \includegraphics[width=0.9\linewidth]{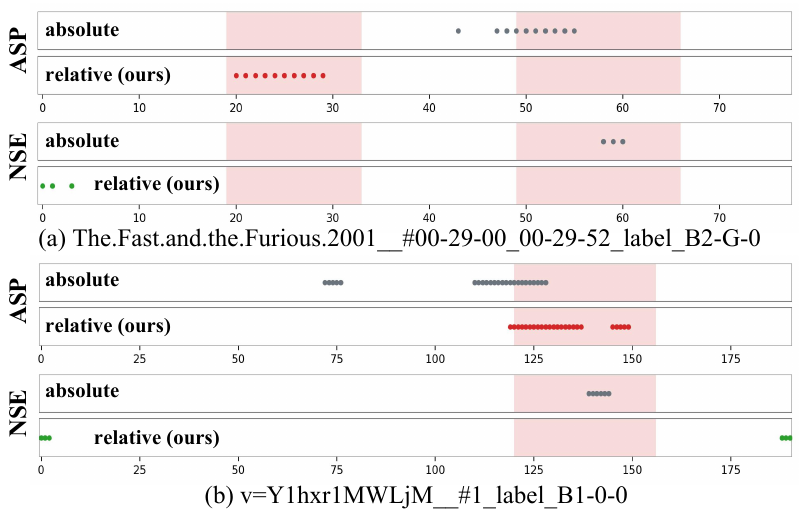}
    \caption{Visualization of snippet mining. GT anomalous intervals are shaded, and dots denote selected snippets.}
    \label{fig:snippet-mining}
\end{figure}

\paragraph{Visualization of Snippet Mining.}
To visualize whether comparing competing responses improves snippet selection, Fig.~\ref{fig:snippet-mining} compares selection using absolute and relative
responses. For ASP, relative response selects clearer anomaly evidence, while
for NSE it avoids ambiguous snippets near anomalous intervals and identifies
more reliable normal evidence. These visualizations provide qualitative evidence that relative response
mining yields cleaner evidence for both objectives and supports the design of
SD-MIL.

\section{Conclusion}
\label{conclusion}

In this paper, we investigate the normal semantic optimization conflict in WS-FAVD. We show that conventional MIL tends to couple anomaly category learning and normal semantic learning within a single bag-level objective, causing normal snippets inside anomalous videos to receive inconsistent supervision and be absorbed by anomaly responses. To address this issue, we propose SD-MIL, a model-agnostic training strategy that decomposes MIL optimization into ASP and NSE. ASP preserves discriminative anomaly learning by mining
abnormal snippets within the anomaly space, while NSE explicitly enhances reliable normal snippets with soft normal supervision.
Extensive experiments show that SD-MIL improves fine-grained detection, mitigates anomaly overactivation, and can be plugged into different WS-FVAD architectures without extra inference modules.

\section*{Acknowledgments}
This work was supported in part by the New Generation Artificial Intelligence-National Science and Technology Major Project under Grant No.2025ZD0123601, in part by the National Natural Science Foundation of China under Grant No. U2641252 and No. 62472060, in part by the Key Research and Development Program of Shaanxi (Program No. 2026JC-ZDGG-42).
\bibliography{aaai2027}

\clearpage
\appendix
\setcounter{secnumdepth}{1}

\input{Supplementary_Metarial}

\end{document}

%% file: Supplementary_Metarial.tex
\section*{Supplementary Material}

This supplementary material provides additional experimental details,
analysis, visualization results, and implementation information for SD-MIL.

\begin{itemize}

    \item \textbf{Experimental Details.}
    Sec.~\ref{app:exp_details} reports the dataset statistics and
    computational environment.

    \item \textbf{Analysis of Normal Suppression.}
    Sec.~\ref{app:normal_suppression} quantitatively analyzes the
    normal-category responses and maximum anomaly responses of normal
    snippets within anomalous videos for VadCLIP and DSANet.

    \item \textbf{Analysis of Anomaly Semantic Preservation.}
    Sec.~\ref{app:anomaly_preservation} evaluates the Top-1 ranking
    accuracy of the ground-truth anomaly category on anomalous snippets.

    \item \textbf{Scope of Normal Semantic Enhancement.}
    Sec.~\ref{app:nse_scope} investigates the effect of applying the
    Normal Semantic Enhancement (NSE) objective to normal videos,
    anomalous videos, or both, demonstrating the complementary role of
    normal evidence from different video types.

    \item \textbf{Training Procedure of SD-MIL.}
    Sec.~\ref{app:training} provides the pseudocode of SD-MIL,
    including snippet selection, anomaly semantic preservation, normal
    semantic enhancement, and joint optimization.

    \item \textbf{Hyperparameter Sensitivity.}
    Sec.~\ref{app:hyperparameter} examines the sensitivity of SD-MIL
    to the top-$K$ base parameters $\rho_A$ and $\rho_N$ and discusses
    the robustness of the default settings.

    \item \textbf{Additional Visualizations.}
    Sec.~\ref{app:visualization} presents additional qualitative
    visualizations of fine-grained prediction curves across different host
    models.

    \item \textbf{Failure Case Analysis.}
    Sec.~\ref{app:failure} presents representative failure cases, analyzes the main challenges faced by SD-MIL, and discusses potential directions for future improvement.

\end{itemize}

\section{Experimental Details}
\label{app:exp_details}
\paragraph{Dataset.}
1) \textbf{UCF-Crime} \cite{realad} comprises 1900 untrimmed
videos, which span 13 distinct categories of anomalous
events. These videos are derived from surveillance recordings captured in a range of indoor environments and street-based scenarios. For experimental consistency, we adopt a standard data split: the training set includes 1610 videos, and the testing set contains 290 videos. 
2) \textbf{XD-Violence}~\cite{Wu2020HLnet} is a large-scale benchmark consisting of 4,754 untrimmed videos collected from movies and YouTube, covering six categories of violent events. The dataset contains 3,954 training videos and 800 testing videos.

\paragraph{Computational resources and software.}
All experiments were conducted on a server equipped with an Intel Xeon
Platinum 8260 CPU @ 2.40 GHz, 376 GiB system memory, and one NVIDIA RTX
A6000 GPU with 48 GB memory. The server ran Ubuntu 22.04.5 LTS. Our
implementation used Python 3.9.19, PyTorch 2.0.1, CUDA 11.7, and cuDNN 8.5.0.

\section{Analysis of Normal Suppression}
\label{app:normal_suppression}
\begin{figure}[h]
    \centering
    \includegraphics[width=1\linewidth]{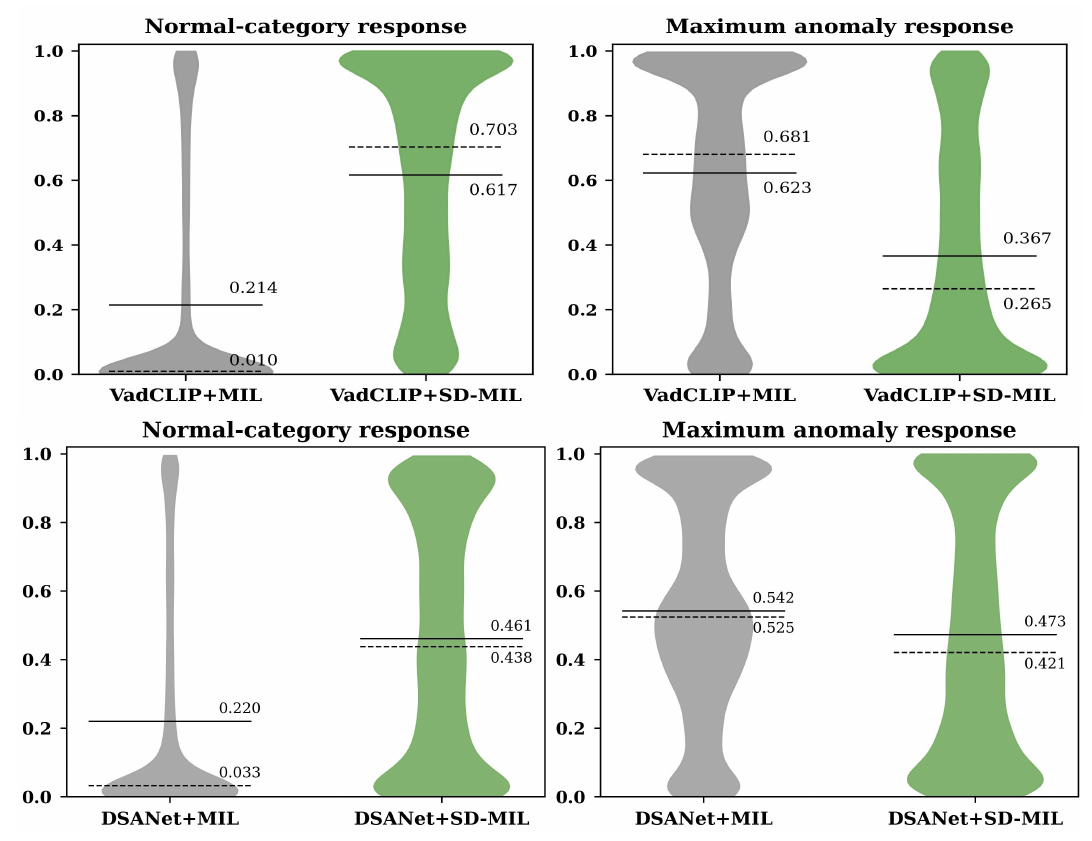}
    \caption{Distribution of normal-category responses and maximum anomaly responses on normal snippets inside anomalous videos for VadCLIP and DSANet, comparing the original MIL objective with SD-MIL. The solid and dashed lines denote the mean and median, respectively.}
    \label{fig:normal-suppresion-sup}
\end{figure}

As shown in Fig.~\ref{fig:normal-suppresion-sup}, SD-MIL consistently increases the normal-category response while reducing the maximum anomaly response on normal snippets inside anomalous videos, for both VadCLIP \cite{vadclip} and DSANet \cite{yin2026dsanet}. 
For VadCLIP, the mean normal-category response increases from 0.214 to 0.617 and the median from 0.010 to 0.703, while the mean maximum anomaly response drops from 0.681 to 0.367 and the median from 0.623 to 0.265. 
For DSANet, the mean normal-category response rises from 0.220 to 0.461 and the median from 0.033 to 0.438, while the mean maximum anomaly response decreases from 0.542 to 0.473 and the median from 0.525 to 0.421. 
These results indicate that SD-MIL effectively alleviates normal semantic suppression and suppresses spurious anomaly activations on normal snippets. 
The improvement is more pronounced on VadCLIP than on DSANet, which is consistent with the fact that DSANet already models normality through learned normal prototypes, making SD-MIL's additional gain less dramatic. Even so, SD-MIL still yields a clear and consistent improvement, confirming the complementarity between semantic decoupling and prototype-based normality modeling.

\section{Analysis of Anomaly Semantic Preservation}
\label{app:anomaly_preservation}
As shown in Table~\ref{tab:anomaly_rank_top1}, SD-MIL slightly improves the Top-1 accuracy of the ground-truth anomaly category among the six anomaly categories, from 91.865\% to 92.009\%. This indicates that SD-MIL does not weaken the relative discriminability among anomaly categories, and the ground-truth anomaly category still remains ranked first for the vast majority of anomalous snippets. Although the gain is modest, the result at least shows that SD-MIL, while introducing normal semantic enhancement, does not damage the discriminability of anomaly semantics themselves. This is also consistent with the design motivation of ASP, which aims to reduce the interference of the normal class in anomaly-category competition while preserving the relative ranking among anomaly categories as much as possible. Therefore, the performance gains of SD-MIL do not rely on sacrificing anomaly-category discrimination, but are achieved while keeping the anomaly-category ranking largely stable.
\begin{table}[t]
\centering
\begin{tabular}{lc}
\toprule
Method & Top-1 Accuracy (\%) \\
\midrule
Baseline + MIL & 91.865 \\
Baseline + SD-MIL & 92.009 \\
\bottomrule
\end{tabular}
\caption{Top-1 accuracy of the ground-truth anomaly category among six anomaly categories on annotated anomalous snippets.}
\label{tab:anomaly_rank_top1}
\end{table}

\section{Scope of Normal Semantic Enhancement}
\label{app:nse_scope}

We further examine where NSE should be applied by comparing variants that apply NSE to normal videos, anomalous videos, or both. As shown in Table~\ref{tab:nse_scope}, ASP alone improves the AVG mAP from 35.56\% to 36.04\%, showing that removing the normal class from anomaly-category competition partially alleviates the optimization conflict. Applying NSE only to normal videos further improves the performance to 36.72\%, indicating that clean normal videos provide useful normal semantic anchors. Applying NSE only to anomalous videos achieves a higher AVG mAP of 36.83\%, suggesting that explicitly restoring normal snippets inside anomalous videos is more directly related to mitigating normal semantic suppression. Finally, applying NSE to both normal and anomalous videos achieves the best performance of 37.04\%, demonstrating that normal evidence from the two video types provides complementary supervision.
\begin{table}[h]
\centering

\begin{tabular}{cccc}
\toprule
ASP & NSE on $V^a$ & NSE on $V^n$ & AVG \\
\midrule
-- & -- & -- & 35.56 \\
\checkmark & -- & -- & 36.04 \\
\checkmark & -- & \checkmark & 36.72 \\
\checkmark & \checkmark & -- & 36.83 \\
\checkmark & \checkmark & \checkmark & 37.04 \\
\bottomrule
\end{tabular}
\caption{Effect of applying NSE to abnormal and normal videos on XD-Violence.}
\label{tab:nse_scope}
\end{table}

\section{Training Procedure of SD-MIL}
\label{app:training}
Algorithm~\ref{alg:sdmil} presents the training procedure of SD-MIL. The method operates on the snippet-level alignment map produced by the host model, decouples anomaly semantic preservation from normal semantic enhancement, and optimizes the two objectives jointly during training.
\begin{algorithm}[t]
\caption{Training SD-MIL}
\label{alg:sdmil}
\begin{algorithmic}[1]
\REQUIRE Training set $\{(V_i, y_i)\}_{i=1}^N$, host model $f_\theta$, hyperparameters $\lambda$, $\rho_A$, $\rho_N$, $\tau$
\ENSURE Updated model parameters $\theta$
\WHILE{not converged}
    \STATE Sample a mini-batch $\mathcal{B}$
    \STATE Initialize $\mathcal{L}_{\mathrm{ASP}} \leftarrow 0$ and $\mathcal{L}_{\mathrm{NSE}} \leftarrow 0$
    \FOR{each video $V_i \in \mathcal{B}$}
        \STATE Obtain the snippet-level alignment map $Z_i = f_\theta(V_i)$
        \STATE Set $K_A \leftarrow \max(\lfloor L_i/\rho_A \rfloor + 1, 1)$ and $K_N \leftarrow \max(\lfloor L_i/\rho_N \rfloor + 1, 1)$
        \STATE Compute anomaly-dominant responses $r^A_{t,c} = z_{t,c} - z_{t,0}$ for $c = 1, \dots, C-1$
        \STATE Select top-$K_A$ snippets for each anomaly class and compute the ASP loss $\ell_{\mathrm{ASP}}(V_i)$
        \IF{$y_i \neq 0$}
            \STATE $z_t^A \leftarrow z_{t,y_i}$
        \ELSE
            \STATE $z_t^A \leftarrow \max_{1 \le c \le C-1} z_{t,c}$
        \ENDIF
        \STATE Compute normal-dominant responses $r_t^N = z_{t,0} - z_t^A$
        \STATE Select top-$K_N$ snippets and compute the NSE loss $\ell_{\mathrm{NSE}}(V_i)$ with soft target $\gamma$
        \STATE $\mathcal{L}_{\mathrm{ASP}} \leftarrow \mathcal{L}_{\mathrm{ASP}} + \ell_{\mathrm{ASP}}(V_i)$
        \STATE $\mathcal{L}_{\mathrm{NSE}} \leftarrow \mathcal{L}_{\mathrm{NSE}} + \ell_{\mathrm{NSE}}(V_i)$
    \ENDFOR
    \STATE $\mathcal{L}_{\mathrm{SD\text{-}MIL}} \leftarrow \mathcal{L}_{\mathrm{ASP}} + \lambda \mathcal{L}_{\mathrm{NSE}}$
    \STATE Update $\theta$ by backpropagating $\mathcal{L}_{\mathrm{SD\text{-}MIL}}$
\ENDWHILE
\end{algorithmic}
\end{algorithm}

\section{Hyperparameter Sensitivity}
\label{app:hyperparameter}
\begin{figure}[h]
    \centering
    \includegraphics[width=1\linewidth]{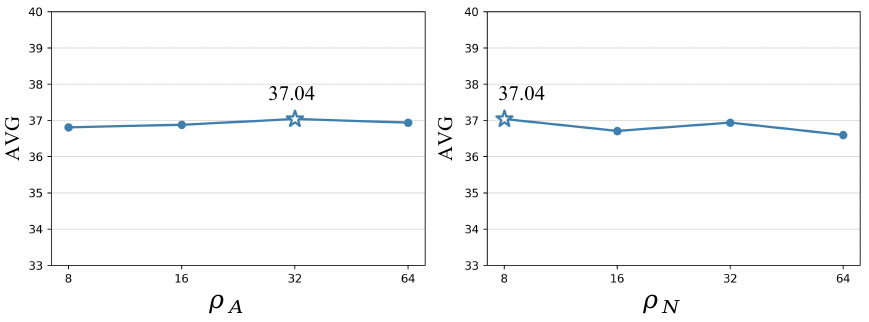}
    \caption{Sensitivity analysis of the top-$K$ base parameters $\rho_A$ and $\rho_N$ on XD-Violence. 
The star marks the selected default setting, which achieves the best performance.}
    \label{fig:hyperparameter-sup}
\end{figure}

As shown in Fig. \ref{fig:hyperparameter-sup}, SD-MIL is generally stable with respect to both $\rho_A$ and $\rho_N$, indicating that the method is not overly sensitive to the exact top-$K$ selection setting. 
For $\rho_A$, the performance remains within a narrow range and reaches the best AVG mAP at $\rho_A = 32$, suggesting that selecting a moderate number of anomaly-dominant snippets provides the most reliable anomaly evidence. 
For $\rho_N$, the best result is obtained at $\rho_N = 8$, while larger values lead to a slight performance drop, implying that normal semantic enhancement benefits from selecting more normal-dominant snippets. 
Overall, these results show that SD-MIL is robust across a broad range of top-$K$ base values, and the default settings strike a good balance between anomaly preservation and normal enhancement.

\section{Additional Visualizations}
\label{app:visualization}
\begin{figure}[h]
    \centering
    \includegraphics[width=1\linewidth]{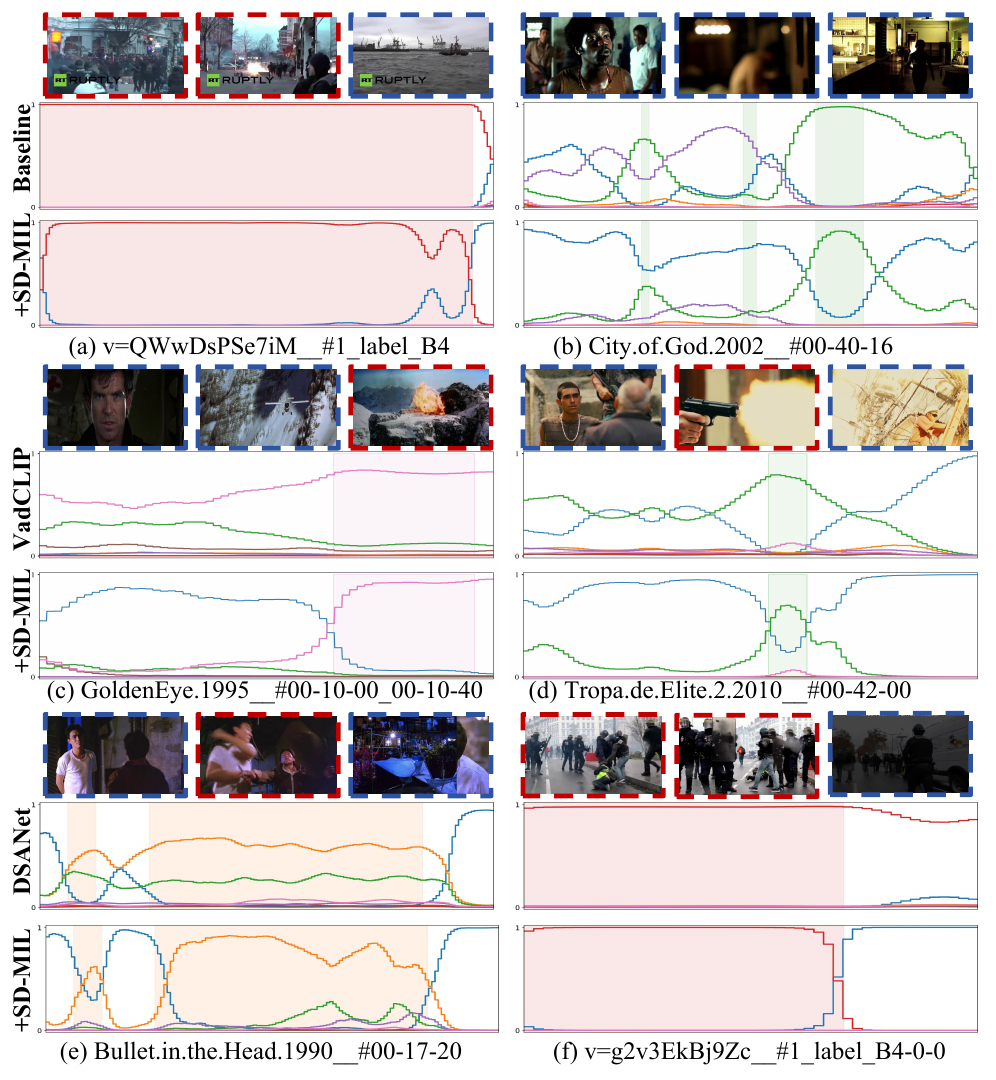}
    \caption{Fine-grained prediction curves comparing the baseline with its SD-MIL variant, together with the corresponding results on VadCLIP and DSANet. Shaded regions indicate ground-truth anomalous intervals.}
    \label{fig:fine-grained-curves-sup}
\end{figure}

As shown in Fig. \ref{fig:fine-grained-curves-sup}, after introducing SD-MIL, the score curves become more aligned with the ground-truth anomalous intervals, the spread of anomaly responses into normal snippets is alleviated, and the selected snippets are more concentrated around the anomalous regions. This trend is consistent across Baseline, VadCLIP \cite{vadclip}, and DSANet \cite{yin2026dsanet}, indicating that SD-MIL can effectively mitigate the over-activation issue in conventional MIL and improve fine-grained localization quality.

\section{Failure Case Analysis}
\label{app:failure}

\begin{figure*}[t]
    \centering
    \includegraphics[width=\linewidth]{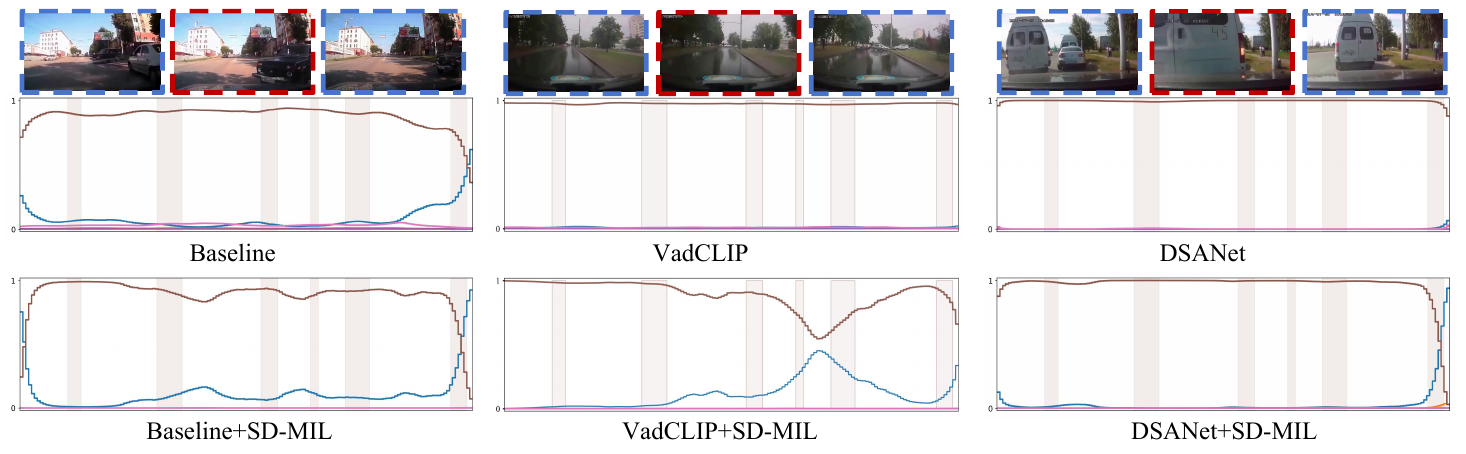}
    \caption{A challenging car-accident example on XD-Violence. The representative frames above the score curves show the pre-accident, accident, and post-accident stages, respectively. We compare the score curves produced by the original MIL objective and SD-MIL on Baseline, VadCLIP, and DSANet. The shaded regions denote the ground-truth anomalous intervals. Although SD-MIL partially alleviates widespread anomaly activations, precisely localizing the accident moments remains challenging for all methods.}
    \label{fig:failure_case}
\end{figure*}

Overall, the quantitative results and qualitative examples from other categories show that SD-MIL can effectively alleviate anomaly over-activation in most cases, leading to responses that are better aligned with the ground-truth anomalous regions while restoring normal semantic responses on normal snippets. However, Fig.~\ref{fig:failure_case} presents a challenging car-accident example. Under the original MIL objective, all three host models assign high anomaly responses to most of the video, rather than concentrating on the annotated accident intervals. After introducing SD-MIL, the widespread activations are partially attenuated, but the anomaly responses still extend over a broad temporal range for all models.

The representative frames in Fig.~\ref{fig:failure_case} further reveal the difficulty of this case. The pre-accident, accident, and post-accident stages share highly related visual contexts, including similar road layouts, nearby vehicles, and driving perspectives. The discriminative evidence of the accident may therefore lie only in brief and subtle changes in vehicle motion or interactions, while its surrounding snippets remain strongly correlated with the accident context. Under video-level supervision, the models can consequently associate this broad accident-related context with the anomaly label, instead of focusing only on the critical collision moment.

Although SD-MIL can recover normal evidence from relatively reliable snippets and partially mitigate normal semantic suppression, it does not explicitly model event-stage transitions, temporal duration, or event boundaries. Future work may therefore benefit from boundary-aware, event-stage-aware, or motion-sensitive temporal modeling to better distinguish the critical accident moment from its visually similar surrounding context.